\documentclass[10pt,twocolumn,letterpaper]{article}

\usepackage[pagenumbers]{cvpr} %

\AtBeginDocument{\captionsetup[table]{skip=4pt}}

\usepackage{algorithm}
\usepackage{algpseudocode}
\usepackage{multirow}

\newcommand{\method}{FTA\xspace}
\newcommand{\methodfull}{Frontier Teacher Agent\xspace}
\newcommand{\dfe}{DFE\xspace}
\newcommand{\sced}{SCR\xspace}
\newcommand{\pizerofive}{$\pi_{0.5}$\xspace}
\newcommand{\tool}[1]{\texttt{\small #1}}

\definecolor{cvprblue}{rgb}{0.21,0.49,0.74}
\usepackage[pagebackref,breaklinks,colorlinks,allcolors=cvprblue]{hyperref}

\def\confName{CVPR}
\def\confYear{2027}

\title{Policy-Conditioned Agentic Teaching:\\LLMs as Teachers that Improve VLA Performance at the Competence Frontier}

\author{%
Shengkai Sun$^{1}$\quad
Baobin Zhang$^{2}$\quad
Zonghao Guo$^{3}$\quad
Wanting Li$^{3}$\\
Zhengtai Xie$^{4}$\quad
Ziming Wang$^{5}$\quad
Wanjin Feng$^{6,*}$\\[0.6em]
{\normalsize $^{1}$Beijing University of Posts and Telecommunications\quad
$^{2}$Institute of Microelectronics, Chinese Academy of Sciences}\\
{\normalsize $^{3}$Institute of Automation, Chinese Academy of Sciences\quad
$^{4}$Lanzhou University}\\
{\normalsize $^{5}$University of Delaware\quad
$^{6}$Tsinghua University}\\[0.4em]
{\small\texttt{sunshengkai@bupt.edu.cn}\quad $^{*}$Corresponding author: \texttt{wanjin\_feng@outlook.com}}
}

\begin{document}
\twocolumn[{%
\renewcommand\twocolumn[1][]{#1}%
\maketitle
\begin{center}
  \includegraphics[width=\linewidth]{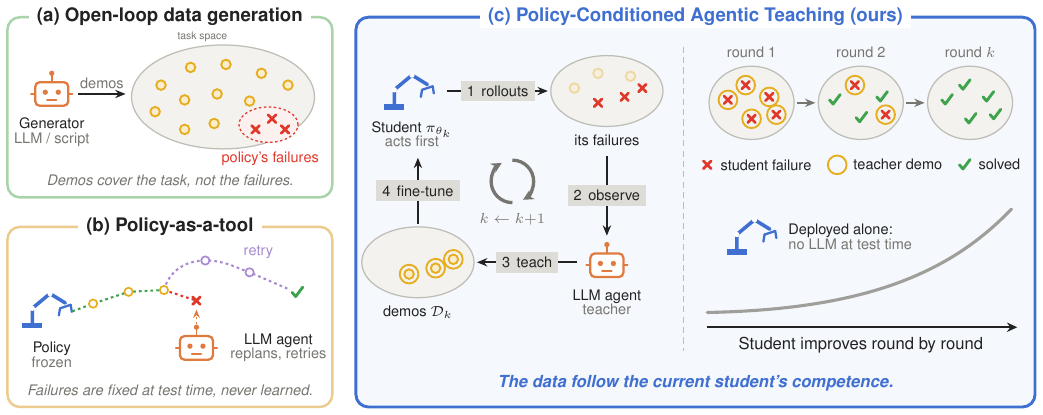}
  \captionof{figure}{\textbf{Three ways to connect a large model and a robot policy.} (a) Open-loop data generation produces demonstrations from the task alone. (b) Policy-as-a-tool lets an agent call a frozen policy to finish the task. (c) In Policy-Conditioned Agentic Teaching (PCAT), the policy attempts first, an LLM agent demonstrates scenes in light of these attempts and repairs the ones the policy fails, and the fine-tuned policy returns for the next round.}
  \label{fig:paradigms}
\end{center}%
}]
\begin{abstract}
Vision-language-action (VLA) policies often struggle to generalize beyond their training demonstrations, whereas large language model (LLM) agents can now solve manipulation scenes in simulation through structured tool calls.
However, existing data generation pipelines ignore the learner, and policy-as-a-tool frameworks assist only at execution time without improving the policy itself.
We introduce Policy-Conditioned Agentic Teaching (PCAT), an iterative paradigm in which an LLM teacher adapts demonstration collection to the student policy's rollouts and evolving capabilities.
We instantiate PCAT with the \methodfull (\method), which converts agentic repairs into trainable demonstrations via clean re-execution and replay verification while enriching data through constrained multi-solution collection.
Across three domain-randomized bimanual tasks in RoboTwin, two rounds of PCAT raise the average success rate of \pizerofive from 12.7\% to 29.7\%.
Ablations confirm that adapting teaching to the student's shifting capabilities is essential for iterative improvement.
PCAT also improves an Action Chunking with Transformers (ACT) policy, providing initial evidence of cross-architecture applicability.
These results show that PCAT turns general-purpose agentic problem solving into learnable demonstrations for stronger held-out generalization.
\end{abstract}

\section{Introduction}
\label{sec:intro}

Vision-language-action (VLA) policies have demonstrated strong manipulation capabilities across diverse tasks, yet generalizing reliably to scenes that depart from their training demonstrations remains a persistent challenge~\cite{intelligence2025pi05,black2024pi0,kim2024openvla,brohan2023rt2}.
At the same time, frontier large language model (LLM) agents without any robot-specific training have recently shown the ability to solve complex manipulation scenes in simulation through structured tool calls~\cite{chen2026astra,zhang2026astra}.
Bridging these two capabilities offers a natural opportunity to transfer the problem-solving competence of a general-purpose agent into a lightweight policy, allowing the robot to generalize more broadly without relying on heavy agentic reasoning at deployment.
Achieving this transfer requires the agent to focus on the policy's actual weaknesses and produce trajectories from which the policy can directly learn.

Existing paradigms address only parts of this loop (Fig.~\ref{fig:paradigms}a, b).
Open-loop data generation pipelines use scripts or foundation models to synthesize demonstrations from task specifications alone~\cite{duan2024manipulate,ha2023scaling,wang2024gensim,wang2024robogen}.
Because data collection is decoupled from the learner, the resulting trajectories neither reflect what the policy can already do nor adapt as the policy improves.
Conversely, policy-as-a-tool frameworks allow an LLM agent to invoke and oversee a policy during execution~\cite{chen2026astra,zhang2026harness}, but the policy typically remains frozen and performance gains depend on keeping the agent in the loop at test time.
Methods that learn from policy failures do collect corrective trajectories where the learner struggles~\cite{liufu2026repo,lu2026tilde,xiao2026pld}, following the broader spirit of interactive imitation learning~\cite{hoque2021thrifty,kelly2019hgdagger,liu2023sirius,ross2011dagger}, yet they rely on task-specific trained teachers or human operators rather than zero-shot foundation models.
Concurrent efforts explore replacing such teachers with LLM agents~\cite{cai2026esi,teng2026agenticteacher}, though they still depend on writing programs for individual failure modes or retaining agentic oversight during deployment.

To close this loop without task-specific teachers or test-time agent overhead, we introduce \textbf{Policy-Conditioned Agentic Teaching (PCAT)} (Fig.~\ref{fig:paradigms}c), a learning paradigm in which a general-purpose LLM agent directly teaches a VLA policy along its evolving competence frontier.
In each round of PCAT, the current student policy first attempts a fresh batch of training scenes.
The teacher agent observes these rollouts, repairs the scenes the student fails from where its attempt goes wrong, also demonstrates the scenes it already solves, and updates the student via fine-tuning before the next round begins.
Because data collection is conditioned on the student's latest attempts, the teaching curriculum naturally tracks the policy's current competence.
At test time, the fine-tuned student acts entirely on its own on held-out scenes, and the teacher is evaluated solely by the student's standalone performance.

Making PCAT practical requires overcoming two obstacles.
First, interactive agentic repairs must be turned into clean training trajectories, because mid-episode interventions retain the student's erroneous prefix and exploratory motions that are unsuitable for imitation learning.
Second, sufficient training data must be gathered within a bounded LLM inference budget, since each LLM decision is costly and solving each scene only once underutilizes the available budget.

\begin{figure*}[t]
  \centering
  \includegraphics[width=\linewidth]{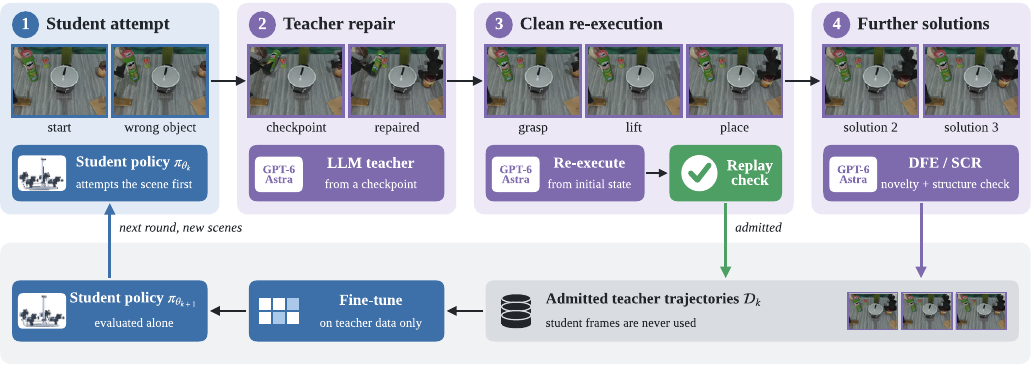}
  \caption{\textbf{Overview of \method, our instance of PCAT}, on one training scene (\texttt{move\_can\_pot}, round 2). The student attempts the scene first; the teacher repairs the failure, re-executes its solution from the initial state, and adds further solutions before the student is fine-tuned on the teacher's trajectories.}
  \label{fig:overview}
\end{figure*}

We address both challenges in our implementation, the \textbf{\methodfull (\method)} (Fig.~\ref{fig:overview}), which re-executes repaired solutions cleanly from the initial state through motion primitives with replay verification and collects multiple structurally consistent solutions per scene.
Evaluating PCAT with \method on randomized bimanual RoboTwin tasks~\cite{chen2025robotwin2}, we find that small batches of teacher demonstrations improve student performance on held-out scenes, whereas standalone student rollouts and policy-as-a-tool baselines yield almost no usable training data.
Moreover, a policy-agnostic teacher degrades performance in later rounds, while policy-conditioned teaching continues to advance the student's success rate.
Together, these results show that an LLM agent with no robot training can turn its ability to solve scenes into standalone policy improvement, provided that its teaching follows the policy's current competence.

Our main contributions are summarized below.
\begin{enumerate}[leftmargin=*,itemsep=2pt,topsep=2pt]
  \item We propose \textbf{Policy-Conditioned Agentic Teaching (PCAT)}, an iterative learning paradigm in which a student policy's current attempts guide what a general-purpose LLM agent demonstrates, enabling round-by-round policy improvement with no LLM required at test time.
  \item We develop the \textbf{\methodfull (\method)}, an instantiation of PCAT that converts agentic repairs into teacher-only, replay-verified demonstrations and extracts multiple distinct, structured solutions per scene within a fixed budget.
  \item We demonstrate on randomized bimanual RoboTwin tasks that PCAT improves student policies over two rounds, while showing that conditioning data collection on the student's evolving failures is essential for sustained gains.
\end{enumerate}

\section{Related Work}
\label{sec:related}

\paragraph{Open-loop data generation.}
Scaling robot learning through automated demonstration synthesis has been widely studied across simulation and real-world settings.
Prior works generate training data through language-guided skill acquisition followed by policy distillation~\cite{ha2023scaling}, LLM-synthesized tasks paired with automated demonstrations~\cite{wang2024gensim,wang2024robogen}, vision-language model (VLM) agents that produce trajectories for behavior cloning~\cite{duan2024manipulate}, code-generated expert controllers such as RoboTwin~\cite{chen2025robotwin2}, or trajectory adaptation from human demonstrations to novel scene configurations~\cite{mandlekar2023mimicgen}.
In all of these pipelines the data are determined by the task and the scene alone and stay the same wherever the learner struggles.
Our approach decides how to teach a scene from the current student's attempt on it.

\paragraph{Policy-as-a-tool.}
Large language and vision-language models have increasingly been integrated into robotic manipulation pipelines as high-level planners over pretrained skills~\cite{ahn2022saycan,shi2025hirobot} or as generators of control code and spatial constraints~\cite{huang2023voxposer,liang2022cap}.
Recent frontier models can also output end-effector actions directly or orchestrate learned policies during execution~\cite{chen2026astra,zhang2026astra}.
For example, Harness VLA invokes a frozen VLA policy as a retryable primitive during contact-rich manipulation phases~\cite{zhang2026harness}.
While these systems leverage foundation models to recover from execution errors, the underlying policy typically remains fixed and task performance depends on retaining the agent in the loop at deployment.
Our paradigm shifts the role of the frontier agent from a test-time controller to an offline teacher whose trajectories are distilled into the student policy, allowing the robot to operate independently at evaluation time.

\paragraph{Learning from policy failures.}
Collecting corrective data in states where a policy fails is a classic strategy for improving policy robustness.
Existing methods along this line differ primarily in how supervision is obtained.
Several works rely on task-specific specialists, such as a residual reinforcement learning policy trained per task in PLD~\cite{xiao2026pld}, a robot foundation model fine-tuned on human task demonstrations in TILDE~\cite{lu2026tilde}, or motion planners and human interventions in RePO-VLA~\cite{liufu2026repo}.
Alternatively, VLAW~\cite{guo2026vlaw} eliminates the external teacher by filtering the policy's own real and world-model-generated rollouts with a learned reward model over iterative updates.
Other studies incorporate large multimodal models around failure states without having them directly demonstrate corrective actions.
For instance, EXIMO~\cite{sukhija2026eximo} uses a VLM to propose language instructions for exploration, SynthDemo-RL~\cite{kingetsu2026synthdemo} employs an LLM to tune a data-generating teacher without observing student rollouts, and related frameworks focus on failure detection, explanation, or synthetic failure generation~\cite{dai2024racer,duan2025aha,lin2026failsafe,liu2023reflect}.
Concurrent works also explore using LLM agents for failure-driven VLA improvement, either by retaining the agent in an embodied flywheel during deployment as in ESI~\cite{cai2026esi} or by synthesizing programmatic controllers for specific failure modes as in Agentic-Teacher~\cite{teng2026agenticteacher}.
Our work instead employs a general-purpose LLM agent to demonstrate scenes after observing the student's attempts, repairing the ones it fails, and distills its demonstrations into a standalone student policy across rounds.

\paragraph{Interactive imitation learning.}
Iterative data collection guided by learner rollouts builds on the foundation of DAgger~\cite{ross2011dagger}, where an expert labels every state visited by the student policy, as well as human-in-the-loop frameworks that trigger expert takeovers only when the learner encounters high-risk or failure states~\cite{hoque2021thrifty,kelly2019hgdagger,liu2023sirius}.
Applying this paradigm directly to an LLM teacher introduces unique structural challenges, as a language model agent operates over high-level motion primitives at a high inference cost and cannot densely relabel individual low-level states.

\section{Problem Formulation}
\label{sec:formulation}

\paragraph{Setting.}
We consider a pretrained VLA student policy $\pi_\theta$ and a language-specified manipulation task on which its initial success rate is low, with task success evaluated by a binary oracle $g(s) \in \{0, 1\}$ over the simulator state $s$.
Scenes are indexed by random seeds under domain randomization and partitioned into $\mathcal{S}_{\text{train}}$ for data collection and $\mathcal{S}_{\text{test}}$ for evaluation.
The teacher $\mathcal{A}$ is an LLM agent interacting with the simulator through a fixed tool interface.

\paragraph{Teaching loop.}
PCAT proceeds in rounds.
In round $k$, the current student $\pi_{\theta_k}$ first attempts each scene $e$ in a fresh batch $\mathcal{S}_k \subset \mathcal{S}_{\text{train}}$, yielding an attempt $\xi_e$.
Conditioned on the scene and this attempt, the teacher returns demonstrations $\mathcal{D}_k = \bigcup_{e \in \mathcal{S}_k} \mathcal{A}(e, \xi_e)$ under a fixed per-scene budget, and the student is fine-tuned as $\theta_{k+1} = \mathrm{FT}(\theta_k, \mathcal{D}_k)$.

\paragraph{Objective.}
We evaluate the student by its standalone success rate on held-out scenes, defined as
\begin{equation}
  J(\theta_{k+1}) = \frac{1}{|\mathcal{S}_{\text{test}}|} \sum_{e \in \mathcal{S}_{\text{test}}} g\big(s_{\text{end}}(\pi_{\theta_{k+1}}, e)\big),
  \label{eq:objective}
\end{equation}
where $s_{\text{end}}(\pi, e)$ denotes the final simulator state reached when $\pi$ executes scene $e$ without the teacher.

\section{Method}
\label{sec:method}
\label{sec:overview}%

We instantiate PCAT with the \methodfull (\method, Fig.~\ref{fig:overview}).
\method repairs failed attempts from checkpoints (Sec.~\ref{sec:observe}), re-executes solutions cleanly from the initial state (Sec.~\ref{sec:trainable}), and collects further solutions of the same scene (Sec.~\ref{sec:richness}). Pseudocode is in the supplementary material.

\subsection{Failure Diagnosis and Repair}
\label{sec:observe}

\begin{figure}[t]
  \centering
  \includegraphics[width=\linewidth]{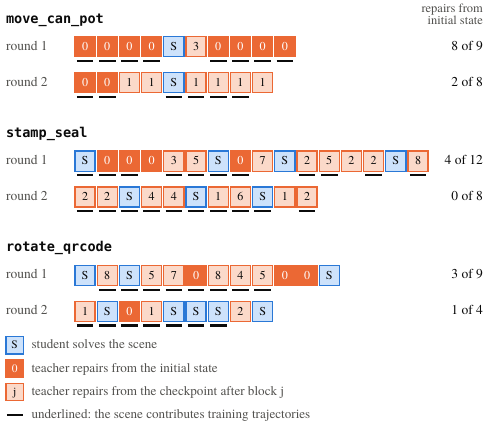}
  \caption{\textbf{What the teacher observes and where it intervenes.} Each cell is one training scene, in the order attempted. S: the student solves it. 0: the teacher repairs from the initial state. $j$: the teacher resumes from the checkpoint after the student's $j$-th action block. Underlined scenes contribute training trajectories. Right: repairs from the initial state, out of all repairs.}
  \label{fig:frontier}
\end{figure}

While the student attempts a scene, the simulator saves a checkpoint after each of its action blocks (Fig.~\ref{fig:frontier}).
Because a student rollout requires only lightweight policy inference whereas each teacher decision involves a high-latency LLM query, this initial attempt incurs negligible overhead while directly exposing whether the student fails and at which stage the execution diverges.

When the student fails a scene, the teacher inspects the attempt and decides both whether to repair the scene and which checkpoint to resume from, written as
\begin{equation}
\begin{aligned}
  (d, c) &= \mathcal{A}_{\text{diag}}(e, \xi_e), \\
  d &\in \{\text{repair}, \text{abandon}\}, \quad c \in \{c_0, c_1, \dots, c_B\},
\end{aligned}
\label{eq:triage}
\end{equation}
where $\mathcal{A}_{\text{diag}}$ is the teacher's diagnosis step, $c_0 = s_0$ is the initial state of the scene, $c_j$ is the checkpoint saved after the student's $j$-th action block, and $B$ is the number of blocks in the attempt.
The teacher abandons any scene it judges cannot be repaired within the budget.
For instance, if the student successfully grasps the target object but fails during placement, resuming directly after the grasp allows the teacher to resolve only the remaining sub-task, substantially reducing LLM decision steps compared to solving the entire episode from scratch.
Scenes the student solves require no repair, but the teacher still demonstrates them from the initial state and collects several solutions as for any other scene (Sec.~\ref{sec:richness}), so the student also sees solutions it did not use on scenes it can already solve.
The student's own successful rollout is not used, so that every training frame comes from teacher primitives.

\subsection{Trajectory Purification and Replay Verification}
\label{sec:trainable}

\begin{figure}[t]
  \centering
  \includegraphics[width=\linewidth]{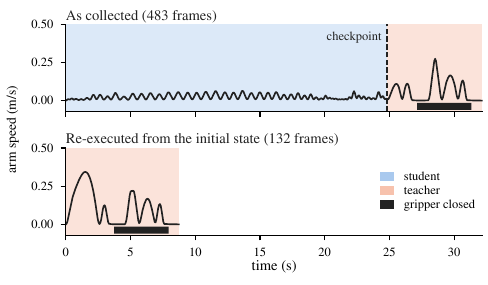}
  \caption{\textbf{From a repaired episode to a trainable trajectory} (the scene of Fig.~\ref{fig:overview}). Arm speed over time. Top: the episode as collected (483 frames). Three quarters are the student's failed motion before the teacher takes over at a checkpoint. Bottom: the teacher's re-execution from the initial state with primitives (132 frames), the only trajectory that is replayed, admitted and used for training.}
  \label{fig:trainable}
\end{figure}

A trajectory produced through mid-episode intervention satisfies the task oracle, but it cannot be used directly for imitation learning.
Because a checkpoint repair begins with the student's rollout prefix, the combined episode retains the student's initial suboptimal motions.
Furthermore, when an LLM agent explores a solution, its raw execution often includes diagnostic probing moves, pauses between reasoning steps, and asynchronous gripper adjustments while the robot arm is still in motion, all of which deviate from the smooth motion distribution expected by a VLA policy.

\method transforms raw agentic repairs into clean, trainable demonstrations through three mechanisms.
First, the teacher operates exclusively through four generic motion primitives, namely \tool{grasp}, \tool{lift}, \tool{place}, and \tool{gripper}.
In this hierarchical interface, the LLM specifies high-level semantic parameters such as the active arm, target object, contact point, lift vector, and placement pose, while the underlying simulator motion planner computes collision-free joint trajectories and restricts gripper actuation to states where the arm is stationary.
These primitives rely solely on general kinematic planning without task-specific scripts or local recovery controllers, ensuring that every movement reflects an explicit teacher command and records an exact joint-space plan.

Second, once a checkpoint repair succeeds, \method discards the hybrid student-teacher episode and instructs the teacher to re-execute the complete solution from the initial state using only motion primitives (Fig.~\ref{fig:trainable}).
Up to the checkpoint, the teacher follows the student's attempt with primitives, and from there it carries out its own repair.
The resulting trajectory keeps the part the student has already completed and corrects the stage where it failed, while every frame comes from verified teacher primitives rather than from the student's motion or the teacher's exploration.
When the repair starts from the initial state, no part of the attempt is kept.
Third, a re-executed trajectory is admitted into the training dataset $\mathcal{D}_k$ only when it passes deterministic replay.
Because resetting a random seed alone does not guarantee identical contact dynamics, \method rebuilds the scene from reset and replays the recorded commands.
Let $n_j$ denote the number of physics steps taken by the $j$-th command, and $\epsilon_t = \|x'_t - x_t\|$ the error in object position at frame $t$, with primes denoting the replay.
The trajectory passes if
\begin{equation}
\begin{aligned}
  V(\tau) ={}& \mathbf{1}[s'_0 \approx s_0] \cdot \mathbf{1}[n'_j = n_j \ \forall j] \cdot \mathbf{1}[g(s'_{\text{end}}) = 1] \\
  & \cdot \mathbf{1}\big[\operatorname*{mean}_t \epsilon_t \le \eta_{\text{mean}} \,\wedge\, \max_t \epsilon_t \le \eta_{\max}\big],
\end{aligned}
\label{eq:replay}
\end{equation}
where $\mathbf{1}[\cdot]$ is the indicator function, $\approx$ compares initial states within numerical tolerance, and $\eta_{\text{mean}}$ and $\eta_{\max}$ are thresholds on the mean and maximum error of the object path.

\begin{figure*}[t]
  \centering
  \begin{subfigure}[t]{0.49\linewidth}
    \centering
    \includegraphics[width=\linewidth]{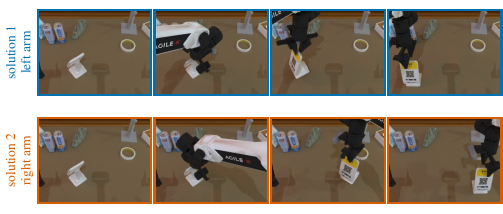}
    \caption{Diagnostic Fork Exploration}
    \label{fig:dfe}
  \end{subfigure}\hfill
  \begin{subfigure}[t]{0.49\linewidth}
    \centering
    \includegraphics[width=\linewidth]{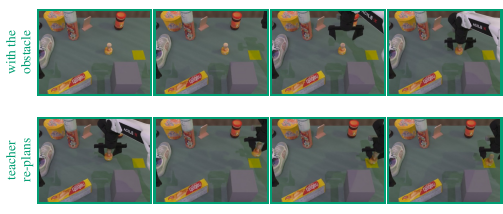}
    \caption{Scene-Changed Re-planning}
    \label{fig:sced}
  \end{subfigure}
  \caption{\textbf{Two sources of multiple solutions} (head camera).
    (a) \dfe changes the decision. Two admitted solutions of one \texttt{rotate\_qrcode} scene start from the same initial state and use different arms.
    (b) \sced changes the scene. A grey box is placed under the admitted arm path of a \texttt{stamp\_seal} scene, and the teacher re-plans its primitives around it.}
  \label{fig:tools}
\end{figure*}

\subsection{Constrained Multi-Solution Collection}
\label{sec:richness}

Because LLM reasoning is computationally expensive, extracting only a single demonstration from each scene with an admitted solution underutilizes the diagnostic effort already invested in understanding the scene geometry.
Once \method obtains an admitted trajectory for a scene, it continues querying the teacher to discover up to $K$ distinct solutions within the remaining per-scene budget, through decision-level branching or environment-level perturbation (Fig.~\ref{fig:tools}).

Through Diagnostic Fork Exploration (\dfe), the teacher revisits either the initial state or an intermediate checkpoint of an admitted solution and proposes alternative high-level decisions, such as switching the active manipulation arm, selecting a different grasp contact point, or altering the approach direction.
Candidate branches are executed as temporary probes and rolled back to provide physical feedback to the teacher before a promising continuation is committed and re-executed as a complete trajectory.
The teacher may instead choose Scene-Changed Re-planning (\sced), in which it places a virtual static obstacle along the arm path of a previously admitted solution while keeping the task objects and goal fixed.
Solving this perturbed scene forces the motion planner and teacher to discover an alternative collision-free route around the obstacle.

\begin{figure}[t]
  \centering
  \includegraphics[width=\linewidth]{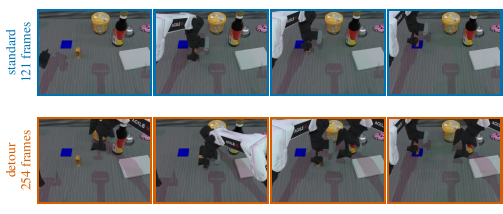}
  \caption{\textbf{A detour that passes the oracle and the novelty test} (\texttt{stamp\_seal}, head camera).
    Top: a standard solution by the left arm.
    Bottom: a further solution of the same scene with an arm handover, twice as long. Only the top one counts toward the collection target.}
  \label{fig:detour}
\end{figure}

To compare two paths $p$ and $q$, we resample both to the same number of points by arc length, trim a fixed portion at each end, and compute the distances $\delta_i$ between the $M$ remaining pairs of corresponding points as
\begin{equation}
  D_{\text{mean}}(p, q) = \frac{1}{M} \sum_{i=1}^{M} \delta_i, \qquad D_{\max}(p, q) = \max_i \delta_i .
  \label{eq:pathdist}
\end{equation}
We call $p$ and $q$ distinct at thresholds $(\alpha, \beta)$, written $R_{\alpha,\beta}(p, q) = 1$, if $D_{\text{mean}}(p, q) \ge \alpha$ and $D_{\max}(p, q) \ge \beta$.
A candidate $\tau$ is novel with respect to an admitted solution $\tau'$ if it uses different arms or follows a distinct route, defined as
\begin{equation}
\begin{aligned}
  \operatorname{Nov}(\tau, \tau') ={}& \mathbf{1}[a \neq a'] \,\vee\, R_{\alpha_o,\beta_o}(o, o') \\
  & \vee\, R_{\alpha_h,\beta_h}(h, h'),
\end{aligned}
  \label{eq:novelty}
\end{equation}
where $a$ is the measured sequence of arms moving the object, $o$ is the object path, $h$ is the end-effector path, and $(\alpha_o,\beta_o)$ and $(\alpha_h,\beta_h)$ are the thresholds for the object path and the end-effector path.
Each candidate must be novel relative to every already admitted solution of the scene.
Solutions often differ in their contact points as well, but this difference does not count toward the novelty test.

Because a capable teacher can still satisfy both the oracle and the novelty test using redundant lifts, detours, or arm handovers (Fig.~\ref{fig:detour}), \method retains a trajectory for training only if its executed primitives follow the canonical sequence of the task, given by
\begin{equation}
  \operatorname{Canon}(\tau) = \mathbf{1}\big[m(\tau) = m^\star\big],
  \label{eq:standard}
\end{equation}
where $m(\tau)$ is the sequence of executed primitives and $m^\star$ is the canonical primitive sequence of the task, with each scene contributing at most $K$ such trajectories.

\section{Experiments}
\label{sec:experiments}

Our experimental evaluation investigates four research questions regarding the effectiveness and design of PCAT.
\begin{itemize}[leftmargin=*,itemsep=0pt,topsep=1pt,parsep=0pt]
  \item \textbf{RQ1: Iterative Improvement.} Does fine-tuning on demonstrations from a general-purpose teacher agent improve a standalone student policy across iterative rounds?
  \item \textbf{RQ2: Data Availability.} Can comparable training data be obtained without a demonstrating teacher, either through autonomous student rollouts or by invoking the policy as a tool?
  \item \textbf{RQ3: Architecture Generalization.} Does the same teaching framework generalize across different student policy architectures?
  \item \textbf{RQ4: Design Contributions.} How much do conditioning collection on the student's attempts and collecting multiple solutions per scene each contribute to teaching performance?
\end{itemize}
We answer them in turn in Secs.~\ref{sec:exp_main}--\ref{sec:exp_ablation}.

\subsection{Experimental Setup}
\label{sec:exp_setup}

\paragraph{Tasks and evaluation.}
We conduct all experiments on the RoboTwin benchmark~\cite{chen2025robotwin2} using the ALOHA AgileX bimanual robot under domain randomization (\texttt{demo\_randomized}), which varies scene backgrounds, lighting, table height, and distractor clutter. We select three tasks on which the pretrained policy initially succeeds in fewer than 30\% of scenes, namely \texttt{move\_can\_pot}, \texttt{stamp\_seal}, and \texttt{rotate\_qrcode}. The cross-architecture evaluation and the ablation studies use \texttt{move\_can\_pot}, which has the lowest initial success rate among the three tasks. Following RoboTwin's scene stability filtering, we draw training scenes sequentially from a fixed pool of stable seeds below 1000 and evaluate every method on a fixed held-out set of the first 100 stable seeds starting from 1000.

\paragraph{Implementation details.}
As our primary student policy, we use the released \pizerofive checkpoint~\cite{intelligence2025pi05} co-trained on RoboTwin tasks without any task-specific fine-tuning. In each round, we collect $N = 15$ admitted teacher trajectories per task and fine-tune the student from the previous round's checkpoint using low-rank adaptation (LoRA)~\cite{hu2022lora} with a frozen image encoder. For the teacher agent, we employ GPT-6 Astra (\texttt{gpt-6-astra})~\cite{chen2026astra,zhang2026astra} at low reasoning effort accessed through the Codex SDK across all teacher-based methods. Each scene is allocated up to 15 minutes and 20 decisions for failure repair, and up to 45 minutes and 30 decisions for generating up to $K = 3$ distinct solutions (30 minutes, 24 decisions and $K = 2$ in round 1 of \texttt{stamp\_seal}). Replay verification (Eq.~\eqref{eq:replay}) uses object-path error thresholds $\eta_{\text{mean}} = 2$\,mm and $\eta_{\max} = 5$\,mm. To compare paths (Eqs.~\eqref{eq:pathdist}--\eqref{eq:standard}), we resample them to 51 points and discard five at each end. The object-path thresholds are $(\alpha_o, \beta_o) = (2.5, 4)$\,cm and the end-effector thresholds are $(\alpha_h, \beta_h) = (3, 6)$\,cm. For all three tasks, the canonical primitive sequence $m^\star$ is one grasp, one lift and one place. Further details are in the supplementary material.

\paragraph{Baselines and reference.}
In each round, PCAT draws training seeds in order until $N$ trajectories are admitted. Unless stated otherwise, the other methods run on these seeds with the same fine-tuning recipe. \textbf{Student only} retains the successful episodes of the student policy on these seeds. \textbf{Teacher only} uses the same teacher, primitives, replay verification and multi-solution collection, but without the student's attempt, so the teacher solves each scene from the initial state on its own, while its student is fine-tuned round by round from the previous round's checkpoint. We evaluate two variants of this baseline: \emph{seed order} draws seeds in order on its own until $N$ trajectories are admitted, and \emph{same scenes} collects only on the scenes that contribute training data to PCAT. \textbf{Harness VLA}~\cite{zhang2026harness} runs its released agent implementation (RPent), where the same LLM plans task stages and invokes the frozen \pizerofive policy for contact-rich phases without motion primitives, checkpoints, or multi-solution collection. It receives the same per-scene limit of 20 LLM decisions as PCAT's repair and, to stay within this budget, no prior exploration phase to build its memory; its successful episodes are exported for fine-tuning. Finally, \textbf{Scripted expert} runs RoboTwin's handwritten task scripts on the round-1 seeds as an upper reference. The ablation PCAT w/o multi-solution (Sec.~\ref{sec:exp_ablation}) also runs on PCAT's seeds. We refer to these matched seeds and decision limits as the same budget below.

\subsection{Iterative Policy Improvement}
\label{sec:exp_main}

\begin{table}[t]
  \centering
  \small
  \setlength{\tabcolsep}{3.5pt}
  \setlength{\tabcolsep}{6pt}
  \begin{tabular}{@{}lccc@{}}
    \toprule
    Task & Initial & Round 1 & Round 2 \\
    \midrule
    \texttt{move\_can\_pot}   & 4  & 22 & 31 \\
    \texttt{stamp\_seal}      & 16 & 26 & 22 \\
    \texttt{rotate\_qrcode}   & 18 & 30 & 36 \\
    \midrule
    Average                   & 12.7 & 26.0 & 29.7 \\
    \bottomrule
  \end{tabular}
  \caption{\textbf{Main results.} Success (\%) of \pizerofive on 100 held-out seeds under domain randomization, evaluated alone. Initial: before any teacher data. Each round adds 15 teacher trajectories collected with the previous checkpoint as the student. PCAT is run with our implementation \method.}
  \label{tab:main}
\end{table}

\begin{figure}[t]
  \centering
  \includegraphics[width=\linewidth]{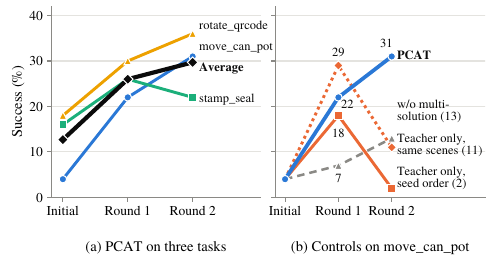}
  \caption{\textbf{Success over rounds on 100 held-out seeds.} (a) PCAT on the three tasks and their average. (b) \texttt{move\_can\_pot}: PCAT, the two Teacher only variants, and PCAT w/o multi-solution.}
  \label{fig:curves}
\end{figure}

Fine-tuning on small batches of teacher demonstrations yields substantial gains in standalone policy performance across all three randomized bimanual tasks (Tab.~\ref{tab:main} and Fig.~\ref{fig:curves}a). After a single round of collection, the average held-out success rate of \pizerofive more than doubles, and a second round provides further improvement on average. The first round raises all three tasks well above their initial checkpoints. In the second round, \texttt{move\_can\_pot} rises further and \texttt{rotate\_qrcode} rises slightly, while \texttt{stamp\_seal} stays within the sampling variation of a 100-seed evaluation relative to the first round and remains above its initial checkpoint.

\subsection{Comparison with Autonomous and Policy-as-a-Tool Baselines}
\label{sec:exp_observe}
\label{sec:exp_compare}%

\begin{table}[t]
  \centering
  \small
  \setlength{\tabcolsep}{4pt}
  \setlength{\tabcolsep}{3.2pt}
  \begin{tabular}{@{}llcccc@{}}
    \toprule
    Task & Source & Scenes & Traj. & Min. & Succ. \\
    \midrule
    \texttt{move\_can\_pot}  & Student only & 0 / 10 & 0 & -- & -- \\
                             & Harness VLA & 0 / 10 & 0  & -- & -- \\
                             & \textbf{PCAT}     & \textbf{8 / 10} & \textbf{15} & \textbf{53} & \textbf{22} \\
                             & Scripted expert & -- & 8 & -- & 38 \\
    \midrule
    \texttt{stamp\_seal}     & Student only & 2 / 16 & 2 & 44 & -- \\
                             & Harness VLA & 3 / 16 & 3  & 40 & 18 \\
                             & \textbf{PCAT}     & \textbf{11 / 16} & \textbf{15} & \textbf{61} & \textbf{26} \\
                             & Scripted expert & -- & 10 & -- & 26 \\
    \midrule
    \texttt{rotate\_qrcode}  & Student only & 1 / 12 & 1 & 75 & -- \\
                             & Harness VLA & 1 / 12 & 1  & 76 & 15 \\
                             & \textbf{PCAT}     & \textbf{8 / 12} & \textbf{15} & \textbf{63} & \textbf{30} \\
                             & Scripted expert & -- & 7 & -- & 39 \\
    \bottomrule
  \end{tabular}
  \caption{\textbf{Other data sources} on the round-1 scenes of each task, with the same teacher model and the same \pizerofive. Scenes: scenes that yield a trajectory / scenes attempted. Traj.: trajectories available for training. Min.: wall-clock minutes per trajectory. Succ.: the student fine-tuned on those trajectories (\%, 100 held-out seeds). The scripted expert gives one trajectory per scene. A dash marks an entry that does not apply or a student that was not trained.}
  \label{tab:compare}
\end{table}

When left to explore autonomously under the \textbf{Student only} baseline, the policy succeeds too rarely to support meaningful self-training, leaving almost no usable trajectories across the three tasks (Tab.~\ref{tab:compare}).

Similarly, exporting successful episodes from \textbf{Harness VLA} does not gather enough successful trajectories within the same budget to train the student policy effectively. Because the harness hands contact-rich phases to the frozen student, it succeeds only where the student can already complete these phases, which is rare on these scenes. As an upper reference, \textbf{Scripted expert} relies on a handwritten script per task.

\subsection{Generalization Across Student Architectures}
\label{sec:exp_students}

To examine whether PCAT extends beyond a single policy architecture or large-scale pretraining recipe, we repeat both collection and fine-tuning rounds on \texttt{move\_can\_pot} using Action Chunking with Transformers (ACT)~\cite{zhao2023aloha} trained from scratch on the 50 official randomized demonstrations. With the same teacher agent and collection protocol, ACT improves in both teaching rounds, rising from 32\% to 34\% and then 39\%. We observe that a smaller policy without large-scale pretraining is prone to catastrophic forgetting if fine-tuned solely on new trajectories (10\% after round 1), so we replay the 50 original demonstrations alongside the admitted teacher trajectories during fine-tuning (details in the supplementary material). This provides initial evidence that our teaching framework transfers to other policy architectures.

\subsection{Ablation Studies}
\label{sec:exp_ablation}

\begin{table}[t]
  \centering
  \small
  \setlength{\tabcolsep}{3pt}
  \begin{tabular}{@{}lcccc@{}}
    \toprule
    Variant & Scenes & Traj. & Round 1 & Round 2 \\
    \midrule
    \textbf{PCAT (full)}               & \textbf{8 / 6} & \textbf{15 / 15} & \textbf{22} & \textbf{31} \\
    Teacher only, seed order  & 5 / 6 & 15 / 15 & 18 & 2  \\
    Teacher only, same scenes & 8 / 6 & 15 / 14 & 29 & 11 \\
    PCAT w/o multi-solution   & 6 / 2 & 6 / 2   & 7  & 13 \\
    \bottomrule
  \end{tabular}
  \caption{\textbf{Ablations} on \texttt{move\_can\_pot} with \pizerofive. Scenes and Traj.: scenes that contribute data and trajectories trained on, in round 1 / round 2. Success (\%) on 100 held-out seeds.}
  \label{tab:ablation}
\end{table}

Our ablations on \texttt{move\_can\_pot} examine conditioning collection on the student's attempts and collecting multiple solutions per scene (Tab.~\ref{tab:ablation} and Fig.~\ref{fig:curves}b).

Conditioning on the student policy proves essential once the learner begins to improve, as shown by both \textbf{Teacher only} variants. In the first round, the initial student fails almost every scene early, so its attempts offer little to follow, and observing the student brings no advantage in round 1 (22\% for PCAT against 18\% and 29\% for the two variants). In the second round, however, the student's capabilities have shifted, and ignoring these changes degrades the student's performance even though both variants collect essentially the same number of trajectories per round as PCAT (around 15 trajectories per round). Specifically, the \emph{seed order} variant drops sharply in the second round, and the \emph{same scenes} variant also regresses even though it teaches the same scenes as PCAT. By contrast, PCAT continues to advance the student in the second round because its interventions adapt to the learner's updated competence frontier. Once the student completes the early stages, PCAT's demonstrations keep these stages as the student performs them and correct only the later ones (Sec.~\ref{sec:trainable}), whereas a teacher that does not observe the student solves the same scenes in its own way. Per-seed changes are in the supplementary material. Tracing the intervention checkpoints across rounds confirms this adaptation directly (Fig.~\ref{fig:frontier}). On \texttt{move\_can\_pot}, the teacher repairs mostly from the initial state in the first round (8 of 9 repairs) and shifts to resuming mostly from intermediate checkpoints inside the student's attempt in the second round (only 2 of 8 from the initial state). On \texttt{stamp\_seal}, one third of the repairs in the first round still start from the initial state (4 of 12), whereas in the second round none do (0 of 8), as all interventions resume from intermediate checkpoints.

Generating additional solutions per scene is equally critical for filling each round within a fixed budget. Removing DFE and SCR restricts the teacher to one trajectory per scene, which yields only 6 trajectories in round 1 and 2 trajectories in round 2 under the same budget, leading to much weaker policy performance. Across all three tasks and two rounds, the 90 trajectories come from 50 scenes, so 40 of them are further solutions of a scene that already contributes a trajectory. Most trajectories (74 of 90) come from scenes the student failed, and the remaining 16 come from scenes it solved on its own. Together, the two ablations show that observing the student decides whether the added data keep helping in the second round, and that multi-solution collection decides whether a round can be filled within the budget.

\section{Conclusion}
\label{sec:conclusion}

We presented Policy-Conditioned Agentic Teaching, in which a general-purpose LLM agent teaches a VLA policy based on its current attempts, and \method, an instance that makes the teacher's demonstrations trainable and fills each round with distinct solutions of the same scenes.
On three RoboTwin tasks under domain randomization, 15 demonstrations per task and round raise a \pizerofive student from 12.7\% to 26.0\% and 29.7\% on average.
The student alone and an agent that uses it as a tool obtain almost no training data, and on \texttt{move\_can\_pot} a teacher that does not observe the student lowers it to 2\% in the second round, where ours reaches 31\%.
More broadly, this paradigm demonstrates that pairing general-purpose LLM agents with policy-conditioned teaching provides a practical way to continually expand the capabilities of VLA models as standalone policies.

\section*{LLM Usage Statement}

\textbf{As part of the method.}
LLMs are a component of the proposed method. The teacher agent that repairs the student's failed attempts, demonstrates the scenes it solves, and chooses checkpoints, motion primitives and their targets, \dfe candidates and \sced obstacles is an LLM (\cref{sec:overview}).
In all reported experiments the teacher's decision model is GPT-6 Astra (\texttt{gpt-6-astra}), accessed through the Codex SDK.
The model runs at low reasoning effort.
The LLM never executes actions directly; every admitted trajectory is verified by the simulator's success oracle and replay verification.

\textbf{In the research and writing.}
Claude (Anthropic) was used to assist with implementing the code, with writing and editing the text, and with preparing the figures.
The method, the experimental design and all reported numbers are the authors' own, and the authors reviewed all content and take responsibility for it.

{
    \small
    \bibliographystyle{ieeenat_fullname}
    \bibliography{main}
}

\clearpage\maketitlesupplementary
\setcounter{table}{0}\setcounter{figure}{0}
\renewcommand{\theHtable}{S\arabic{table}}\renewcommand{\theHfigure}{S\arabic{figure}}\renewcommand{\theHsection}{S\Alph{section}}

\renewcommand{\thesection}{\Alph{section}}\setcounter{section}{0}

\raggedbottom\setlength{\textfloatsep}{10pt plus 2pt minus 1pt}\setlength{\dbltextfloatsep}{10pt plus 2pt minus 1pt}\setlength{\abovedisplayskip}{6pt plus 2pt minus 1pt}\setlength{\belowdisplayskip}{6pt plus 2pt minus 1pt}

\section*{Overview}

This supplementary document provides comprehensive implementation specifications, benchmark protocols, extended experimental baselines, and mechanistic analyses supporting the main paper.\par

\textbf{Section A:} Algorithmic formulation of the Frontier Teacher Agent (FTA).\par

\textbf{Section B:} Teacher agent architecture, interaction interface, and verification protocol.\par

\textbf{Section C:} Experimental benchmark specifications, domain randomization sanitization, and optimization recipes.\par

\textbf{Section D:} Per-task data collection dynamics and transition throughput.\par

\textbf{Section E:} Baseline implementations, ablation settings, and performance across teaching rounds.\par

\textbf{Section F:} Cross-architecture generalization on a compact ACT student and replay of the base demonstrations.\par

\textbf{Section G:} Benchmark expansion to tool-use manipulation (\texttt{beat\_block\_hammer}) and round efficiency.\par

\textbf{Section H:} Task geometry and the alignment of teacher and student grasps.\par

\textbf{Section I:} Taxonomy of failure modes and multi-solution execution records.\par

\textbf{Section J:} Mathematical notations and formal definitions.\par

\section{Algorithmic Formulation}\label{sec:suppl_pseudocode}

Policy-Conditioned Agentic Teaching (PCAT) is the teaching paradigm. Algorithm~1 describes its implementation, the Frontier Teacher Agent (FTA), on a training scene $e\in\mathcal S_{\rm train}$. The student acts alone at evaluation.\par

$K$ counts verified solutions in the original scene. A replay-verified student success occupies one slot and provides a novelty reference, leaving up to $K-1$ further slots in the original-scene session. Only teacher demonstrations enter training. The separate training quota is $N=15$ per task and round in the main experiments.\par

\begin{figure*}[t]\small\hrule\smallskip
\textbf{Algorithm 1. Frontier Teacher Agent (FTA) on a Training Scene}\par
Require: Student policy $\pi_\theta$, Teacher agent $\mathcal{A}$, Scene instance $e \in \mathcal{S}_{\text{train}}$, Target quota $K$\par\smallskip
\begin{tabular}{@{}r@{\quad}p{.59\textwidth}@{\quad}p{.33\textwidth}@{}}
1 & Roll out the student and save a checkpoint after each action chunk. & Let $\xi_e$ denote the rollout. \\
2 & Initialize the original-scene solution set $\Sigma_e$ and the set $S$ of verified SCR solutions to $\emptyset$. & SCR uses a changed initial scene. \\
3 & If $\xi_e$ succeeds, verify the recorded rollout and add it to $\Sigma_e$ on acceptance. & A verified student success occupies one slot. \\
4 & Otherwise diagnose the failure and choose a checkpoint $c^*$ or abandon the scene. & Return $\emptyset$ on abandonment. \\
5 & \quad Attempt repair from $c^*$ within the repair budget. & Preserve completed stages as a reference. \\
6 & \quad If no repair is verified, return $\emptyset$; otherwise add the verified repair to $\Sigma_e$. & A hybrid repair is a reference for re-execution. \\
7 & While $|\Sigma_e|<K$ and multi-solution budget remains: &  \\
8 & \quad Try a new plan from the initial state, probe an alternative decision with DFE, or replan in a modified scene with SCR. & \\
9 & \quad For SCR, verify the solution in the changed scene and add it to $S$ on acceptance. & Track separately from the original scene. \\
10 & \quad For an original-scene candidate, require success, replay verification, and novelty against every trajectory in $\Sigma_e$ before adding it. & Eqs.~(3)--(5) \\
11 & For each teacher solution in $(\Sigma_e\setminus\{\xi_e\})\cup S$: & Use the initial state of its own scene. \\
12 & \quad If the solution includes student actions or exploratory moves, have the teacher re-execute it from reset using only primitives. & Sec.~B.5 \\
13 & \quad Verify the resulting primitive trajectory by replay from reset. & Apply Eq.~(3) to the final trajectory. \\
14 & \quad Retain the verified trajectory if it meets the applicable novelty test and $\operatorname{Canon}(\tau)=1$. & Eqs.~(5)--(6) \\
15 & Return up to $K$ retained teacher demonstrations for this scene. & \\
\end{tabular}\smallskip\hrule\end{figure*}

\section{Teacher Implementation and Operational Protocol}\label{sec:suppl_teacher}

\subsection{Interaction Interface and Execution Safety}

The high-level reasoning core of FTA is instantiated with GPT-6 Astra (\texttt{gpt-6-astra}) configured under low reasoning effort, accessed programmatically via the Codex SDK. Communication between the agent and the simulator follows a synchronous, isolated exchange:\par

\textbf{Per-Turn Observation Packet:} At each decision step, the host environment provides a strictly bounded state packet containing measured kinematics (6-DoF object poses, end-effector poses, joint positions/velocities, and binary contact signals), previous command feedback, task-oracle progress flags, active physical checkpoint handles, remaining phase budgets, and active tool schemas.\par

\textbf{JSON Action Output:} The teacher responds with a schema-validated JSON payload containing the selected tool identifier, target parameters, a deterministic physics-step bound, and a structured decision rationale.\par

\textbf{Sandbox Execution Constraints.} To prevent policy hallucinations and ungrounded physical actions, the host environment operates as an execution sandbox:\par

1. The teacher is deprived of external execution privileges (no shell, arbitrary file system, or simulator internal state mutation).\par

2. The success oracle $g$ is immutable and hardcoded within the simulator backend.\par

3. No external local planner interpolates missing decisions; malformed JSON commands or planning rejections immediately abort the current step without state alteration.\par

4. Trajectory admission requires simultaneous passage through the environment success oracle $g$ and the open-loop state-replay verification operator $\mathcal{V}(\tau)$ (Eq. (3)).\par

\subsection{Motion Primitives and Action Abstraction}

For trainable demonstrations the teacher selects actions from four RoboTwin manipulation primitives: \texttt{grasp}, \texttt{lift}, \texttt{place}, and \texttt{gripper}. The teacher selects semantic arguments---including manipulator arm (\texttt{left} or \texttt{right}), target object, annotated surface contact index, pre-grasp offset, 3D lift vectors, and 6-DoF destination poses---while the native collision-aware motion planner computes smooth joint-space paths. During exploration the interface also permits bounded end-effector moves and student continuations (\texttt{run\_vla}). Checkpoint, probing, and verification tools support collection. Table 1 summarizes the empirical tool utilization across 101 fully logged FTA sessions.\par

\begin{table}[t]\centering\small\setlength{\tabcolsep}{3pt}
\begin{tabular}{@{}lp{.40\columnwidth}r@{}}\toprule
Tool & Function & Calls \\\midrule
\texttt{execute} & Dispatches a validated motion primitive (718) or bounded end-effector motion (66) & 784 \\
\texttt{grasp\_candidates} & Queries annotated contact points and kinematically reachable grasp poses & 221 \\
\texttt{verify\_task} & Triggers oracle validation, replay fidelity check, and pairwise trajectory novelty evaluation & 185 \\
\texttt{checkpoint\_restore} & Restores a saved physical state; restoring $c_0$ initiates an alternative plan from reset & 167 \\
\texttt{dfe\_probe} & Dispatches exploratory search branches from reset or a saved checkpoint & 158 \\
\texttt{checkpoint\_create} & Serializes current joint kinematics and physical object poses & 149 \\
\texttt{dfe\_commit} & Restores the probed branch root and executes the selected candidate for full execution & 80 \\
\texttt{triage} & Categorizes failure mode, deciding whether to repair from checkpoint $c^*$ or abandon & 48 \\
\texttt{run\_vla} & Temporarily yields execution to the student policy for trajectory continuation & 13 \\
\texttt{finish} & Formally closes the current scene once alternative exploration saturates & 8 \\
\texttt{obstacle\_candidates} & Proposes collision bounding boxes intersecting the active arm swept volume & 1 \\
\texttt{sced\_start} & Spawns a physical obstacle to initialize Scene-Changed Re-planning (SCR) & 1 \\
\bottomrule\end{tabular}
\caption{Cumulative tool invocations across 101 logged FTA collection sessions (including re-execution passes).}
\end{table}

\subsection{Phased Prompting Pipeline}

The collection process is governed by a three-phase state machine configured with specialized system prompts:\par

1. \textbf{Diagnosis Phase:} The teacher inspects the failed rollout and its checkpoints. It abandons the scene if it judges that recovery is infeasible within the budget. Otherwise it chooses a restart point $c^* \in \{c_0,\ldots,c_B\}$ based on the failure, including $c_0$ when a fresh attempt is appropriate (main paper, Eq.~(2)).\par

2. \textbf{Repair Phase:} The teacher is prompted to retain nominal student progress up to $c^*$ and synthesize subsequent stages using motion primitives, culminating in a mandatory call to \texttt{verify\_task}.\par

3. \textbf{Multi-Solution Synthesis Phase:} After the first verified solution, the teacher uses Diagnostic Fork Exploration (DFE) to probe another decision from reset or a saved checkpoint, or Scene-Changed Re-planning (SCR) to plan around an obstacle added along the previous arm path. DFE proposals may change the arm, contact point, or approach direction. A different contact point alone does not satisfy the novelty criterion (Sec.~C.4).\par

\subsection{Computational Budget Allocation}

To prevent unbounded execution, each scene operates under strict operational budgets:\par

\textbf{Repair Phase:} Up to 15 minutes or 20 teacher decisions, whichever limit is reached first.\par

\textbf{Multi-Solution Phase:} The default limits are 45 minutes, 30 decisions, and $K=3$. The shorter budget reported for Round~1 of \texttt{stamp\_seal} is 30 minutes, 24 decisions, and $K=2$.\par

Both phase clocks pause while a teacher decision is pending. The minutes in supplementary Table~2 measure elapsed time for the original collection session, including those waits. Main-paper Table~2 reports wall-clock minutes per trajectory.\par

\subsection{Trajectory Canonicalization via Initial-State Re-Execution}

When a repair succeeds from an intermediate checkpoint, the teacher uses the hybrid episode as a reference. Starting at $c_0$, it reproduces the stages completed by the student with primitives and then carries out the repair. A repair starting at $c_0$ has no student prefix to reproduce.\par

The host then replays the recorded commands of the complete primitive trajectory from reset and applies Eq.~(3) before training selection. Table~2 records where each selected training trajectory was collected.\par

\section{Experimental Benchmark and Training Protocol}\label{sec:suppl_details}

\subsection{Benchmark Environments}

All tasks are evaluated on the dual-arm AgileX ALOHA platform within the RoboTwin simulation environment under full domain randomization (\texttt{demo\_randomized}). The benchmark spans three standard manipulation domains:\par

\textbf{Can Relocation (\texttt{move\_can\_pot}):} \emph{"Use one arm to pick up the can and move it to beside the pot."}\par

\textbf{Seal Stamping (\texttt{stamp\_seal}):} \emph{"Grab the stamp and stamp it onto the colored mat."}\par

\textbf{QR Reorientation (\texttt{rotate\_qrcode}):} \emph{"Pick up the QR code board and rotate it so the QR code faces you."}\par

Task success is strictly determined by RoboTwin's native, unaugmented \texttt{check\_success} oracle.\par

\subsection{Dynamic Sanitization and Dataset Partitioning}

RoboTwin advances the scene physics after reset with no policy actions and rejects unstable initial configurations before collection or evaluation.\par

\textbf{Seed Splitting:} The regular collection pools start at 123 (\texttt{move\_can\_pot}), 125 (\texttt{stamp\_seal}), and 124 (\texttt{rotate\_qrcode}). We take stable seeds in order, all below 1000. Round~1 of \texttt{stamp\_seal} also includes pilot seed 102. Evaluation is performed on the first 100 stable seeds starting at index 1000 (spanning seeds 1000--1109 for \texttt{move\_can\_pot}, 1000--1110 for \texttt{stamp\_seal}, and 1000--1123 for \texttt{rotate\_qrcode}). Held-out evaluation seeds are isolated within the infrastructure and inaccessible during collection.\par

\subsection{Policy Architecture and LoRA Adaptation}

The base student policy is the publicly released RoboTwin $\pi_{0.5}$ checkpoint, co-trained across 50 RoboTwin tasks (checkpoint step 29,999), before task-specific fine-tuning. The network takes as input the natural language instruction, three visual perspective camera streams (center, left wrist, right wrist, each padded and resized to $224 \times 224$), and joint proprioceptive states. The model outputs joint-position chunks of horizon 50, executed open-loop per chunk. Maximum episode lengths are limited to 400 action steps (8 full chunks).\par

Fine-tuning is implemented via OpenPI using Low-Rank Adaptation (LoRA):\par

Rank 16 is applied to the 2B Gemma vision-language backbone;\par

Rank 32 is applied to the 300M action expert transformer;\par

The SigLIP vision encoder and base parameters remain completely frozen.\par

Training is performed with a batch size of 32, a warmup over the first 5\% of steps, and subsequent decay to 10\% of peak learning rate. Optimization steps scale strictly at 7 steps per admitted demonstration (105 steps for 15 trajectories). Round 1 optimizes from the pre-trained checkpoint at a peak learning rate of $2.5 \times 10^{-5}$. Round 2 resumes from the fine-tuned Round-1 checkpoint at $1.25 \times 10^{-5}$. Pre-training normalization statistics are frozen throughout all rounds. Held-out evaluation is stochastic and unprivileged, exhibiting a binomial standard error of approximately $4\text{--}5\%$ across 100 seeds.\par

\subsection{Replay Fidelity, Novelty, and Canonical Filtering}

\textbf{Replay Verification (Eq. (3)):} The initial states must match within tolerance ($10^{-5}$ for positions and joint angles, $10^{-4}$ for velocities, $10^{-3}\,\text{N}$ for contact forces). Each recorded command must use the same number of physics steps on replay, the replay must satisfy the task oracle, and the mean and maximum object-path errors must be at most 2 and 5\,mm, respectively.\par

\textbf{Novelty Evaluation (Eqs. (4)--(5)):} Compare a candidate with each admitted solution from the same initial scene. For every pair, at least one of the following must hold. Resample each path at 51 equally spaced arc-length points and discard five at each end.\par

1. The measured sequences of arms that transported the object are both nonempty and differ.\par

2. Both objects move at least 5\,cm from start to finish, and the mean and peak object-path differences are at least 2.5 and 4\,cm.\par

3. Both tool-center paths of the compared arm are at least 10\,cm long, and their mean and peak differences are at least 3 and 6\,cm.\par

\textbf{Canonical Trajectory Filter (Eq. (6)):} For the three main tasks, the ordered sequence of executed actions must equal $(\texttt{grasp},\texttt{lift},\texttt{place})$. Commands that execute zero physics steps contribute no action to this sequence.\par

\section{Per-Task Collection Dynamics and Transition Throughput}\label{sec:suppl_per_task}

Table 2 details the iterative collection statistics of FTA across both teaching rounds.\par

\begin{table*}[t]\centering\small\setlength{\tabcolsep}{3pt}
\begin{tabular}{@{}ll*{12}{c}@{}}\toprule
 & & \multicolumn{6}{c}{Scenes} & \multicolumn{4}{c}{Training trajectories} & \multicolumn{2}{c}{Session means} \\
\cmidrule(lr){3-8}\cmidrule(lr){9-12}\cmidrule(lr){13-14}
Task & Round & Tried & Solved & Init. & Ckpt. & Unres. & Contrib. & From reset & DFE & SCR & Re-exec. & Dec. & Min. \\\midrule
\texttt{move\_can\_pot} & R1 & 10 & 1 & 8 & 1 & 1 & 8 & 11 & 4 & 0 & 0 & 18.5 & 73 \\
 & R2 & 9 & 1 & 2 & 6 & 3 & 6 & 10 & 2 & 0 & 3 & 14.8 & 52 \\
\texttt{stamp\_seal} & R1 & 16 & 4 & 4 & 8 & 3 & 11 & 5 & 0 & 1 & 9 & 21.6 & 64 \\
 & R2 & 11 & 3 & 0 & 8 & 1 & 10 & 2 & 5 & 0 & 8 & 25.0 & 77 \\
\texttt{rotate\_qrcode} & R1 & 12 & 3 & 3 & 6 & 0 & 8 & 6 & 2 & 0 & 7 & 26.8 & 72 \\
 & R2 & 9 & 5 & 1 & 3 & 0 & 7 & 8 & 4 & 0 & 3 & 24.2 & 49 \\
\textbf{Total} &  & \textbf{67} & \textbf{17} & \textbf{18} & \textbf{32} & \textbf{8} & \textbf{50} & \textbf{42} & \textbf{17} & \textbf{1} & \textbf{30} & --- & --- \\
\bottomrule\end{tabular}
\caption{FTA collection by task and round. Scene columns count attempted FTA scenes, unaided student solves during FTA collection, repairs started at reset or a checkpoint, unresolved repairs, and scenes contributing training data. The four source columns show how the 15 training trajectories were collected for each task and round. From reset includes repairs begun at reset in the original session. Re-exec.\ counts training trajectories obtained in separate re-execution sessions. Dec.\ and Min.\ are mean teacher decisions and elapsed minutes per original session with a complete log.}
\end{table*}

\textbf{Evolution of Repair Dynamics.} On both \texttt{move\_can\_pot} and \texttt{stamp\_seal}, a larger proportion of repairs began at an intermediate student checkpoint in Round 2 than in Round 1. Astra chooses where to resume based on the stage at which the student fails, allowing it to preserve progress made before the intervention.\par

\section{Comparative Baselines and Ablation Protocols}\label{sec:suppl_ablations}

\subsection{Teacher-Only Baseline and Multi-Round Divergence}

The Teacher-Only baseline uses the same teacher model (\texttt{gpt-6-astra}), primitives, replay verification, and multi-solution collection as FTA. The teacher solves each scene from $c_0$ without a student rollout. In each subsequent round, its student is fine-tuned from that baseline's own previous checkpoint.\par

\textbf{Seed-Order Sampling:} The baseline takes stable seeds in order until it has 15 canonical training demonstrations per round. Round~2 continues after the last seed processed in Round~1.\par

\textbf{Matched-Scene Sampling:} The candidate pool consists of the scenes that contributed training trajectories to FTA in that round. The two teachers can draw their final demonstrations from different subsets of this pool.\par

\textbf{Performance across rounds.} On \texttt{move\_can\_pot}, the seed-order Teacher-Only baseline achieved $18\%$ success after Round 1 and $2\%$ after Round 2 on the 100 held-out seeds (main paper, Table 3). On the same task, FTA retained 13 of its 22 Round-1 successes in Round~2, lost nine, and solved 18 previously unsuccessful seeds, for 31 successes in total. These are paired outcomes of the reported stochastic evaluations.\par

\subsection{Additional Benchmark Baselines}

\textbf{Harness VLA:} We use the released implementation with RoboTwin and $\pi_{0.5}$. To match FTA's repair budget, we allow 20 decisions per scene and omit the preliminary exploration phase that builds its memory. Harness VLA solved 0/10, 3/16, and 1/12 scenes across the three tasks.\par

\textbf{Student only:} In a separate baseline run on the Round-1 scenes, the initial student produces 0/10, 2/16, and 1/12 replay-verified successful episodes on the can, stamp, and QR tasks, respectively (main paper, Table~2). The Solved column in supplementary Table~2 counts the student's attempts that succeeded during FTA collection.\par

\textbf{Scripted Demonstrator:} Generates demonstrations on FTA Round-1 scenes using RoboTwin's programmatic expert script (\texttt{play\_once}).\par

\textbf{PCAT w/o multi-solution ($K=1$).} With the same seeds and repair protocol, collection stops at the first valid teacher demonstration per scene. On \texttt{move\_can\_pot}, Round~1 yielded 6 trajectories (42 optimization steps) and Round~2 yielded 2 (14 steps).\par

\section{Architectural Generalization on Compact Policies (ACT)}\label{sec:suppl_second_student}

To evaluate whether the PCAT paradigm generalizes beyond overparameterized vision-language foundations, we deploy Action Chunking with Transformers (ACT) as an alternative student architecture.\par

\subsection{Model Configuration and Baseline Setup}

ACT is configured according to official RoboTwin specifications: chunk size 50, hidden dimension 512, feedforward dimension 3200, ResNet-18 visual backbones, optimized via AdamW ($\text{lr} = 10^{-5}$, weight decay $10^{-4}$). The initial model is trained from scratch for 6,000 epochs on the 50 official demonstrations of \texttt{move\_can\_pot}.\par

\subsection{Capacity Constraints and Replay Regularization}

ACT is a compact, task-specific policy trained with full parameter updates. Fine-tuning exclusively on the 15 new teacher trajectories yielded only $10\%$ success on the held-out evaluation seeds. To mitigate catastrophic forgetting in this low-capacity student, we mix the original demonstrations with the new teacher trajectories so that fine-tuning continues to reinforce previously learned skills.\par

To choose the data mix, we trained three variants from the initial ACT at a learning rate of $10^{-5}$. The first used 50 official demonstrations and 15 teacher trajectories once each for 400 epochs. The second repeated the teacher trajectories three times and trained for 270 epochs. The third used only the teacher trajectories for 500 epochs. On 28 separate validation seeds, the initial ACT solved 8 scenes and the three variants solved 11, 6, and 0 scenes, respectively.\par

We adopted the first variant. On 100 held-out evaluation seeds, success rose from $32\%$ for the initial ACT to $34\%$ after Round 1. In Round 2, we used the same recipe with the 50 official demonstrations and 14 new teacher trajectories, reaching $39\%$. These results provide initial evidence that PCAT extends to a second student architecture.\par

\section{Benchmark Expansion to Tool-Use Manipulation}\label{sec:suppl_bbh}

To demonstrate the applicability of PCAT to dynamic, contact-rich manipulation tasks, we extend evaluation to a fourth environment in RoboTwin: \textbf{\texttt{beat\_block\_hammer}} (\emph{"Grab the hammer and beat the block with the hammer head."}). This task requires grasping a non-symmetric tool, executing an unconstrained transit, and striking a target block with dynamic kinetic impact.\par

\begin{table}[t]\centering\small\setlength{\tabcolsep}{3pt}
\begin{tabular}{@{}p{.48\columnwidth}cc@{}}\toprule
Method & Round 1 & Round 2 \\\midrule
Initial Student ($\pi_{0.5}$) & 19 & --- \\
\textbf{FTA (Ours)} & \textbf{46} & \textbf{49} \\
Scripted Expert (7 trajectories) & 48 & --- \\
Teacher Only (Seed Order) & 51 & 56 \\
Teacher Only (Matched Scenes) & 38 & 48 \\
\bottomrule\end{tabular}
\caption{Held-out success rates on \texttt{beat\_block\_hammer} across 100 evaluation seeds under identical training protocols.}
\end{table}

\subsection{Learning Dynamics and Round Efficiency}

FTA more than doubled the initial student's success rate in the first teaching round, from $19\%$ to $46\%$. With the same candidate scenes, FTA reached $46\%$ after one round, close to the $48\%$ reached by Teacher Only after two rounds. That baseline reached $38\%$ in its first round. The seed-order Teacher Only baseline reached $51\%$ and $56\%$ in the two rounds, respectively.\par

\section{Task Geometry and the Value of Student Conditioning}\label{sec:suppl_conditioning}

We compare grasp configurations on \texttt{move\_can\_pot} and \texttt{beat\_block\_hammer} to examine when observing the student may help the teacher choose demonstrations.\par

To quantify the kinematic alignment between demonstrations and student policy distributions, we measure the joint-space configuration of the grasping arm (6-DoF) at the instant of initial gripper closure. For any demonstration set $\mathcal{D}_{\text{train}}$ and student rollout set $\mathcal{D}_{\text{eval}}$, we define the kinematic divergence $\Delta_{\text{grasp}}$ as:\par

\[\Delta_{\text{grasp}}=\frac{1}{|\mathcal D_{\text{train}}|}\sum_{\tau\in\mathcal D_{\text{train}}}\min_{\xi\in\mathcal E_{a(\tau)}}\|\mathbf q_{\text{grasp}}(\tau)-\mathbf q_{\text{grasp}}(\xi)\|_2\]

Here $a(\tau)$ is the grasping arm and $\mathcal E_{a(\tau)}$ contains only student evaluation grasps made with that same arm.\par

\begin{table}[t]\centering\small\setlength{\tabcolsep}{3pt}
\begin{tabular}{@{}llcc@{}}\toprule
Data & Student & Can & Hammer \\\midrule
FTA R1 & Initial & 1.95 & 0.04 \\
Teacher Only R1 & Initial & 2.03 & 0.05 \\
\textbf{FTA R2} & FTA R1 & \textbf{0.93} & \textbf{0.07} \\
Teacher Only R2 & FTA R1 & 1.29 & 0.08 \\
\emph{Spread} & --- & 1.90 & 0.04 \\
\bottomrule\end{tabular}
\caption{Joint-space kinematic grasp divergence (rad) between training demonstrations and student policy executions at initial gripper closure. Inherent Dataset Spread denotes the mean pairwise distance across all training demonstrations within each task.}
\end{table}

\subsection{Interpretation across Tasks}

1. \textbf{Hammer task (\texttt{beat\_block\_hammer}).} The hammer starts in the same position in each scene, while the target block changes position. Both teachers' demonstrations are close to the student's grasps. In Round 1, the mean distances to the initial student are 0.04 rad for FTA and 0.05 rad for Teacher Only. Even without observing the student, the teacher demonstrates grasps similar to those the student already uses.\par

2. \textbf{Can task (\texttt{move\_can\_pot}).} The can admits a wider range of grasps. Comparing both sets of Round-2 demonstrations with the same Round-1 FTA student, the mean grasp distance is smaller for FTA (0.93 rad) than for Teacher Only (1.29 rad). Across these two tasks, the observations suggest that conditioning on the student may be more useful when the teacher's default grasps differ from those of the current student.\par

\section{Failure Mode Taxonomy and Recovery Mechanisms}\label{sec:suppl_failures}

We summarize unresolved repairs, canonical filtering, and individual planning rejections. These observations use different units of analysis.\par

1. \textbf{Unresolved repairs.} Eight repairs ended without an admitted trajectory. The scene logs record repair-budget exhaustion for five, a run error for one, and no stop reason for two. The five budget stops include seeds 136, 137, and 143 in Round~2 of \texttt{move\_can\_pot}.\par

2. \textbf{Canonical sequence enforcement.} A trajectory can satisfy the task oracle and novelty test yet contain an extra manipulation. Figure~6 of the main paper illustrates this distinction on \texttt{stamp\_seal}: the longer solution includes an arm handover and therefore fails the ordered-sequence criterion of Eq.~(6).\par

3. \textbf{Planning rejections.} The logs record 132 planning rejections among 784 \texttt{execute} calls. After a rejection, the teacher can adjust the pre-grasp approach, select another contact point, or restore a checkpoint.\par

\section{Mathematical Notations and Formal Definitions}\label{sec:suppl_math}

To ensure reproducibility, the mathematical operators utilized throughout the main text and supplementary material are formalized below:\par

\textbf{State Space and Trajectories:} Let $s_t \in \mathcal{S}$ denote the full physical simulator state at step $t$, and $a_t$ denote the joint-space action at that step. A completed trajectory is defined as $\tau = (s_0, a_0, s_1, a_1, \dots, s_T)$.\par

\textbf{Terminal Oracle Operator ($g$):} A binary indicator mapping the final environment state to task completion:\par

\[g(s_T) \in \{0, 1\}\]

\textbf{Deterministic Replay Verification ($\mathcal V$).} Primes denote the replay from reset. Let $n_j$ count physics steps for command $j$ and $\epsilon_t$ be the distance between the original and replayed object positions at frame $t$.\par

\[\begin{aligned}
\mathcal V(\tau)=\mathbb I\big[&s'_0\approx s_0 \land (\forall j,\ n'_j=n_j)\\
 &{}\land g(s'_{\rm end})=1\\
 &{}\land \operatorname{mean}_t\epsilon_t\le 2\,{\rm mm}\\
 &{}\land \max_t\epsilon_t\le 5\,{\rm mm}\big].
\end{aligned}\]

\textbf{Trajectory Arc-Length Resampling:} Each object or tool-center path is resampled to 51 equally spaced points by arc length. Trimming five at each end leaves $M=41$ paired distances for Eq.~(4):\par

\[\tilde{\mathbf{p}} = \{\mathbf{p}_6, \mathbf{p}_7, \dots, \mathbf{p}_{46}\}\]

\textbf{Spatial novelty.} For solutions of the same initial scene, compare the measured transporting-arm sequences $a,a'$ and the object and tool-center paths:\par

\[\begin{aligned}
\operatorname{IsNovel}(\tau,\Sigma_e)&=\bigwedge_{\tau'\in\Sigma_e}\operatorname{Nov}(\tau,\tau'),\\
\operatorname{Nov}(\tau,\tau')&=\mathbb I[a\ne a']\lor R_o\lor R_h.
\end{aligned}\]

The arm-sequence test requires both sequences to be nonempty. $R_o$ and $R_h$ require both the mean and peak path differences to meet their respective thresholds and the motions to meet the minimum lengths or displacements in Sec.~C.4.\par

\textbf{Canonical filter.} Let $m(\tau)$ be the ordered sequence of commands that executed at least one physics step. For the three main tasks:\par

\[\begin{aligned}
\operatorname{Canon}(\tau)&=\mathbb I[m(\tau)=m^\star],\\
 m^\star&=(\texttt{grasp},\texttt{lift},\texttt{place}).
\end{aligned}\]

\end{document}